%% file: main.tex
\pdfoutput=1

\documentclass[journal]{IEEEtran}

\input{preamble}

\usepackage{cite}
\usepackage[hidelinks]{hyperref}
\usepackage[capitalize]{cleveref}
\crefname{section}{Sec.}{Secs.}
\Crefname{section}{Section}{Sections}
\Crefname{table}{Table}{Tables}
\crefname{table}{Tab.}{Tabs.}

\title{TacSpace: Kinematic Hand-Cloud Querying\\
with Spatial Tactile-Geometric Fusion\\
for Contact-Rich Dexterous Manipulation}

\author{
{Xingting Li}$^{1*}$,
{Yifan Han}$^{2*}$,
{Yue Yuan}$^{1*}$,
{Wei Hou}$^{1*}$,
{Han Liu}$^{1}$,
{Congsheng Xu}$^{2}$,
{Chuqiao Lyu}$^{3\dagger}$,
{Shoujie Li}$^{4\dagger}$,
{Wenbo Ding}$^{1\dagger}$
\thanks{{$*$}These authors contributed equally to this work.}
\thanks{{$^1$}Shenzhen Ubiquitous Data Enabling Key Lab, Shenzhen International Graduate School, Tsinghua University, Shenzhen 518055, China.}
\thanks{{$^2$}School of Artificial Intelligence, Shanghai Jiao Tong University, Shanghai 200030, China.}
\thanks{{$^3$}Xspark AI, Shenzhen, China.}
\thanks{{$^4$}School of Mechanical and Aerospace Engineering, Nanyang Technological University, Singapore 639956, Singapore.}
\thanks{{$\dagger$}\raggedright
Corresponding authors: Chuqiao Lyu, lvcq@xsparkai.com;
Shoujie Li, lsj20@mails.tsinghua.edu.cn;
Wenbo Ding, ding.wenbo@sz.tsinghua.edu.cn.}
}

\makeatletter
\g@addto@macro\@maketitle{%
  \vspace{-0.4em}
  \begin{center}
    \setcounter{figure}{0}%
    \def\@captype{figure}%
    \includegraphics[width=\textwidth]{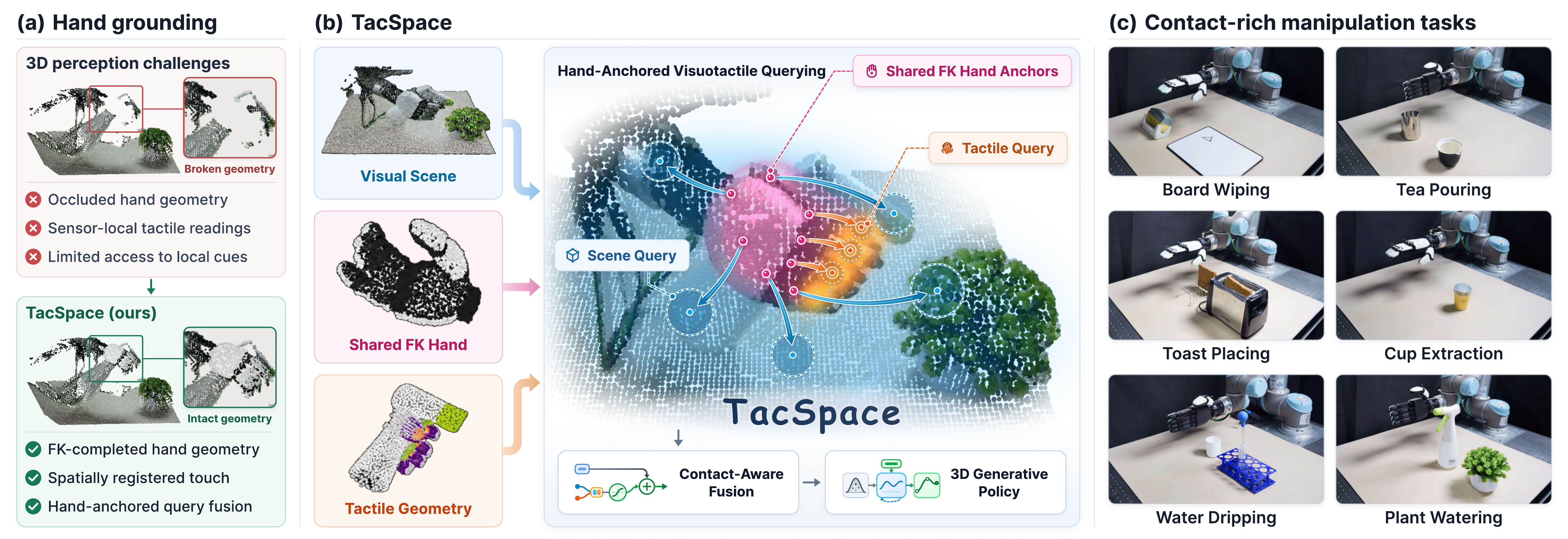}%
    \vspace{-2.2pt}%
    \caption{\textbf{TacSpace overview.} \textbf{(a)} Forward kinematics (FK) completes occluded hand geometry and spatially registers fingertip touch on shared 3D hand-surface anchors. \textbf{(b)} Visual and tactile branches extract local features at shared FK anchors, which are aggregated via a global query to condition a flow-matching action expert. \textbf{(c)} Six real-world contact-rich manipulation tasks.}%
    \label{fig:teaser}%
  \end{center}
  \vspace{-0.8em}
}
\makeatother

\begin{document}
\maketitle

\begin{abstract}
Contact-rich dexterous manipulation requires accurate geometric alignment and fine-grained multi-finger force regulation, yet single-view 3D policies suffer from hand self-occlusion and lack direct contact feedback. Existing visual-tactile methods often omit full 3D hand morphology or pool visual and tactile features globally, failing to link fingertip forces with local object geometry. We present TacSpace, a language-conditioned, hand-anchored 3D visual-tactile policy framework. Using forward kinematics, TacSpace samples the articulated hand surface into both the RGB-D scene cloud and three-axis fingertip tactile cloud in a shared robot-base frame, completing occluded hand geometry while establishing shared 3D anchors for spatially aligned scene and tactile encoding. It then fuses language, robot state, and global observations into a base condition to query local visual-tactile features at these anchors, and injects the retrieved features via a gated residual into flow-matching action generation, coupling finger-level contact feedback with nearby object surfaces. Across six real-world contact-rich tasks, a single multi-task TacSpace policy achieves a 77.8\% mean success rate, outperforming the strongest baseline by 13.4 percentage points and generalizing across zero-shot and few-shot out-of-distribution variations. Ablations and counterfactual analyses confirm higher 3D hand-target accuracy and stable contact-phase predictions under occlusion. Project page and videos are available at \href{https://tacspace2026.github.io/}{\color{RoyalBlue}https://tacspace2026.github.io}.
\end{abstract}


\section{Introduction}
\label{sec:introduction}

\IEEEPARstart{V}{ision-language-action} (VLA) models have advanced general-purpose robotic manipulation by mapping natural language instructions and visual observations to robot actions~\cite{pmlr-v270-kim25c,BlackK-RSS-25}. Point clouds provide manipulation policies with an explicit 3D representation of object shape and spatial layout~\cite{ze2024dp3}. Recent 3D foundation policies such as FP3~\cite{yang2026fp3} and 3D VLAs~\cite{Chen_2026_PointACT,li2026pointvla} incorporate this geometric information into language-conditioned action generation. In contact-rich dexterous manipulation, spatial reasoning extends to individual fingers, which must coordinate their motions to establish and maintain multiple contacts with an object.

Coordinating these contacts through vision alone is challenging (Fig.~\ref{fig:teaser}a). During grasping, the fingers frequently occlude one another and obscure the object surfaces they touch, leaving single-view point clouds incomplete at the hand--object interface. Even when the fingertips are visible, their geometry provides no direct measurement of the normal and shear forces that sustain a grasp. Fingertip tactile sensors provide these measurements even under occlusion, yet tactile images and sensor readings~\cite{pmlr-v229-guzey23a,lin2024hato} only indicate where contact occurs on the sensor surface rather than where it occurs in the scene as the hand moves. Each tactile sensing element (taxel) occupies a fixed site on a finger, yet its position in the scene changes as the finger bends: motion along the viewing direction can produce little image displacement, and an occluded taxel projects onto a visible surface at a different depth, making it difficult to relate force changes to finger motion through image-space alignment alone. Prior work encodes fingertip poses~\cite{huang2026spatiallyanchoredtactileawareness}, organizes taxels in a hand-centric graph~\cite{wu2025canonicalrepresentationforcebasedpretraining}, or uses forward kinematics (FK) to register taxels in the scene point cloud~\cite{pmlr-v270-huang25e,li2026transdexpretrainingvisuotactilepolicy} so a policy can relate force changes to fingertip motion relative to nearby object surfaces. However, existing 3D taxel registration is either limited to single-axis arrays on two-finger grippers~\cite{pmlr-v270-huang25e} or projects only contacted taxel coordinates on multi-fingered hands without co-located three-axis force channels~\cite{li2026transdexpretrainingvisuotactilepolicy}, and neither models full hand geometry, leaving occluded finger links unspecified.

A second challenge is preserving local contact information during fusion. Existing visual-tactile policies typically pool merged visual-tactile point clouds~\cite{pmlr-v270-huang25e} or combine pooled visual features with separately encoded force signals at the global level~\cite{li2026transdexpretrainingvisuotactilepolicy}. In dexterous manipulation, the relevance of each contact depends on the task and the current hand configuration. Pressing a spray trigger, for instance, requires one finger to move while the others stabilize the bottle. Aggregating each modality into a global summary before task conditioning removes direct access to these individual contact sites.

\begin{figure*}[!t]
    \centering
    \includegraphics[width=\textwidth]{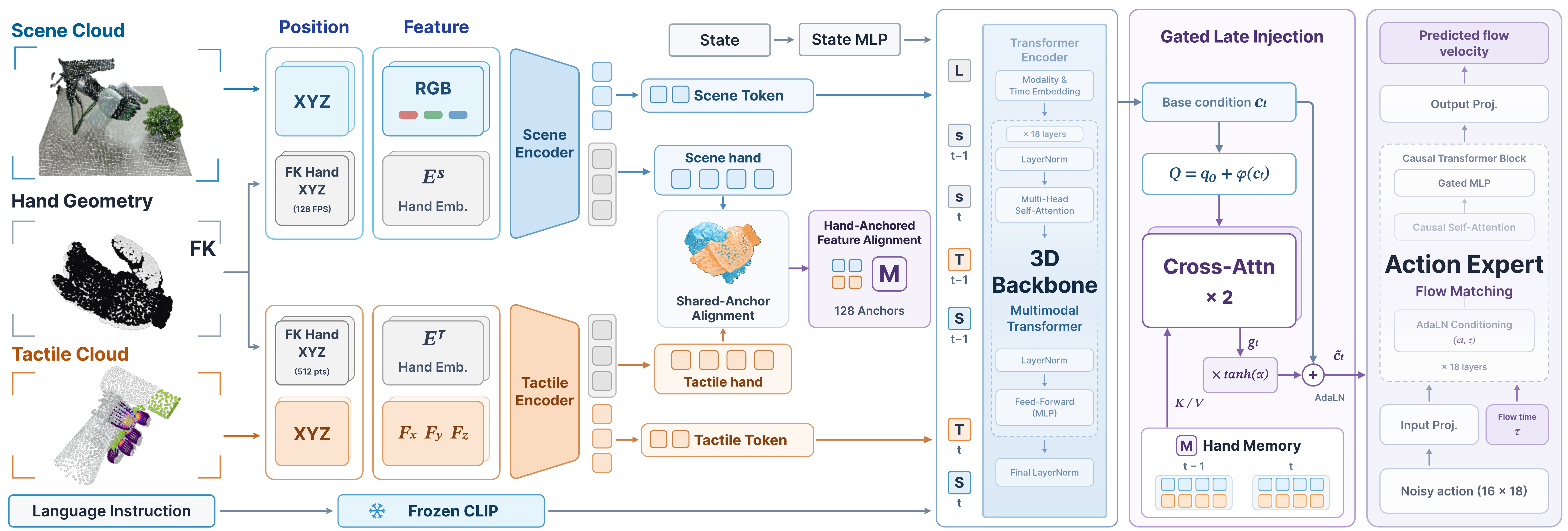}
    \caption{\textbf{TacSpace architecture.} Scene and tactile encoders map FK-augmented clouds to global tokens and a shared-anchor hand memory $M_t$. A multimodal encoder fuses seven tokens into $c_t$. This condition guides a query over scene and tactile features at shared hand anchors, and a gated residual adds the retrieved correction $g_t$ to $c_t$ to form $\widetilde{c}_t$ before action generation.}
    \label{fig:havita_pipeline}
\end{figure*}

To address both challenges, we introduce \textbf{TacSpace}, a language-conditioned, hand-anchored 3D visual-tactile policy framework (Figs.~\ref{fig:teaser}b and~\ref{fig:havita_pipeline}). Our key observation is that the same hand kinematics determine both the geometry of occluded fingers and the locations of tactile measurements. We therefore use FK to sample the articulated hand surface and augment both the RGB-D scene cloud and the three-axis tactile point cloud with these samples, supplying missing hand geometry while defining shared anchors for extracting local scene and tactile features across two observations. A multimodal Transformer first combines global scene and tactile tokens with language and robot state to form a base action condition, which then guides a cross-attention query over the hand anchors. A gated residual incorporates the retrieved features into the action condition immediately before the flow-matching action expert~\cite{lipman2023flow} generates the next action chunk.

We evaluate TacSpace across six real-world contact-rich dexterous manipulation tasks (Fig.~\ref{fig:teaser}c). TacSpace achieves a mean success rate of 77.8\%, outperforming the best-performing baseline by 13.4 percentage points, and generalizes effectively to unseen scene, object, and lighting variations in both zero-shot and few-shot settings. Ablations and quantitative analyses further show that hand-anchored visual-tactile fusion substantially improves hand--object alignment under occlusion and 3D hand-target prediction accuracy. Our main contributions are threefold:
\begin{itemize}
    \item We introduce a kinematic hand-cloud representation that models the hand under occlusion and provides shared 3D anchors for extracting local scene and tactile features.
    \item We propose a condition-guided readout that selects local visual-tactile features after global multimodal fusion and refines the action condition through a gated residual.
    \item We validate TacSpace across six real-world contact-rich manipulation tasks under nominal and out-of-distribution settings, and examine how hand-anchored geometry and touch guide control through ablations, spatial action sensitivity, 3D hand-target accuracy, counterfactual modality perturbations, and visual-tactile attention dynamics.
\end{itemize}

\section{Related Work}
\label{sec:related_work}

\subsection{3D and Vision-Language-Action Policies}
\label{sec:related_3d}
Vision-language-action (VLA) models offer a promising paradigm for generalist robotic manipulation by grounding language instructions and visual observations into control actions. OpenVLA and RT-2 predict discrete action tokens from 2D images~\cite{pmlr-v270-kim25c,zitkovich2023rt2}, while continuous policies generate action chunks via flow matching, conditional variational autoencoders, or diffusion~\cite{BlackK-RSS-25,zhao2023act,chi2024diffusionpolicy,octo2024}. However, 2D images lack explicit depth, motivating policies that act in 3D. DP3 and iDP3 apply diffusion to single-view point clouds~\cite{ze2024dp3,ze2024idp3}, while other 3D policies use voxels, multi-view renderings, or lifted 3D features~\cite{shridhar2023peract,gervet2023act3d,goyal2024rvt2,ke2025diffuseractor}. To leverage pretrained representations, subsequent works pretrain 3D encoders~\cite{Chen_2024_CVPR} or lift 2D foundation models to 3D~\cite{Jia_2025_CVPR}. At the policy level, FP3 learns language-conditioned diffusion on point clouds~\cite{yang2026fp3}, while PointACT pairs a pretrained VLM with a 3D action expert~\cite{Chen_2026_PointACT} and PointVLA injects point clouds into pretrained VLAs~\cite{li2026pointvla}. For multi-fingered hands, recent works collect demonstrations via arm--hand teleoperation or portable motion capture~\cite{qin2023anyteleop,wang2024dexcap} and model cross-joint coordination with structural action transformers~\cite{lei2026sat}. Yet vision-only 3D policies face self-occlusion in hand--object interaction and lack force feedback. TacSpace addresses both limitations by anchoring and querying 3D scene and tactile clouds on the hand morphology for flow-matching action generation.

\subsection{Tactile Representations for Manipulation}
\label{sec:related_tactile}
Tactile sensing provides direct contact feedback for manipulation, where common representations encode 2D tactile images or raw sensor readings~\cite{pmlr-v229-guzey23a,lin2024hato}, or pretrain 2D touch embeddings via self-supervised and multimodal objectives~\cite{higuera2024sparsh,yang2024unitouch}. However, because contact locations shift continuously in 3D space as the fingers move, 2D representations alone cannot localize where forces act in the scene. To introduce spatial context, SaTA encodes wrist-frame fingertip poses with Fourier features to modulate 2D tactile-image tokens via FiLM~\cite{huang2026spatiallyanchoredtactileawareness}; however, feature-space pose conditioning neither reconstructs occluded 3D hand surfaces nor co-locates contacts with external 3D scene geometry. Moving to explicit 3D representations, 3D-ViTac maps taxels into a 3D point cloud~\cite{pmlr-v270-huang25e}, but only models single-axis normal forces on two-finger grippers. On multi-fingered hands, recent work groups sensor poses, normalized taxel coordinates, and three-axis forces into a canonical graph in the local hand frame~\cite{wu2025canonicalrepresentationforcebasedpretraining}. Yet this confines tactile geometry to discrete sensor patches, without full hand morphology or world-frame 3D scene alignment. Our representation instead samples the full hand via FK and anchors three-axis tactile points on it in the shared base frame.

\subsection{Visual-Tactile Fusion for Dexterous Manipulation}
\label{sec:related_visuotactile}
In dexterous manipulation, vision provides global scene context while touch captures local contact states, requiring visual-tactile policies to effectively fuse both modalities for action generation. Prior methods combine tactile features with 2D visual embeddings~\cite{huang2026spatiallyanchoredtactileawareness,wu2025canonicalrepresentationforcebasedpretraining,calandra2018more} or merge visual and tactile points into a global condition~\cite{pmlr-v270-huang25e}. Other works attend across visual and force tokens~\cite{pmlr-v205-chen23d} or project contacts onto object clouds for grasp adaptation~\cite{liang2026adadexgrasp}. TransDex pretrains a 3D encoder via masked object reconstruction and fuses compressed spatial tokens with 2D CNN force features through attention~\cite{li2026transdexpretrainingvisuotactilepolicy}. For pretrained policies, AT-VLA gates touch during contact to preserve visual-language features~\cite{li2026atvla}, while ReTouch predicts future touch to refine action chunks online~\cite{zhang2026retouchempoweringcontactrichdexterous}. However, existing fusion strategies mostly operate in 2D image space or at the global feature level, without explicitly linking each finger's contact feedback to adjacent 3D object geometry. TacSpace instead formulates visual-tactile fusion as hand-anchored querying, coupling local contact feedback with surrounding 3D object geometry across the hand. A gated residual then injects these coupled local cues into the action condition, enabling precise finger control without disturbing the global multimodal context.

\section{Method}
\label{sec:havita_method}

TacSpace uses the articulated hand surface to relate fingertip forces to nearby scene geometry (Fig.~\ref{fig:havita_pipeline}). The scene and tactile encoders produce global observation tokens and local features at shared hand anchors. We retain the local features until the policy has integrated the global tokens with language and robot state. The resulting action condition guides a query over the anchors and receives the retrieved information through a gated residual before action generation.

\subsection{Kinematic Hand-Cloud Querying}
\label{sec:havita_rep}

The same kinematic model locates the tactile sensors and the hand surfaces hidden from the camera. For each observation $i\in\{t-1,t\}$, we use the measured end-effector pose and joint angles to transform $N_H=512$ hand-surface samples into the robot-base frame by forward kinematics (FK). In each frame, we select $K=128$ anchors $H_i^{S}$ from the resulting hand cloud $H_i$ using deterministic farthest point sampling (FPS) initialized at a fixed surface index. Sharing these indices allows the two encoders to extract local scene and tactile features at the same 3D hand locations.

\indent\textbf{3D tactile representation.}
Each fingertip carries 120 tactile sensing elements (taxels). FK maps the $N_T=600$ taxel positions into the robot-base frame, yielding $X_i^{\mathrm{tax}}$. We retain the measured forces $F_i$ in the local sensor frames, with one normal component $F_n$ and two tangential components $F_{t_1}$ and $F_{t_2}$. We append the full hand cloud to the taxel observations,
\begin{equation}
    P_i^{T} =
    \begin{bmatrix}
        X_i^{\mathrm{tax}} & F_i \\
        H_i & E^{T}
    \end{bmatrix}
    \in \mathbb{R}^{(N_T+N_H)\times 6}.
    \label{eq:havita_tactile}
\end{equation}
Each row of $E^{T}$ repeats a learned three-channel vector for hand-surface samples, preserving the six-channel input format. A point-source embedding distinguishes these samples from taxels reporting zero force. As a finger moves, FK updates the hand geometry and taxel positions in the robot-base frame while the force components remain aligned with the sensor surface. This allows the policy to relate changes in normal and tangential forces to 3D finger motion.

\begin{figure*}[t]
    \centering
    \includegraphics[width=\textwidth]{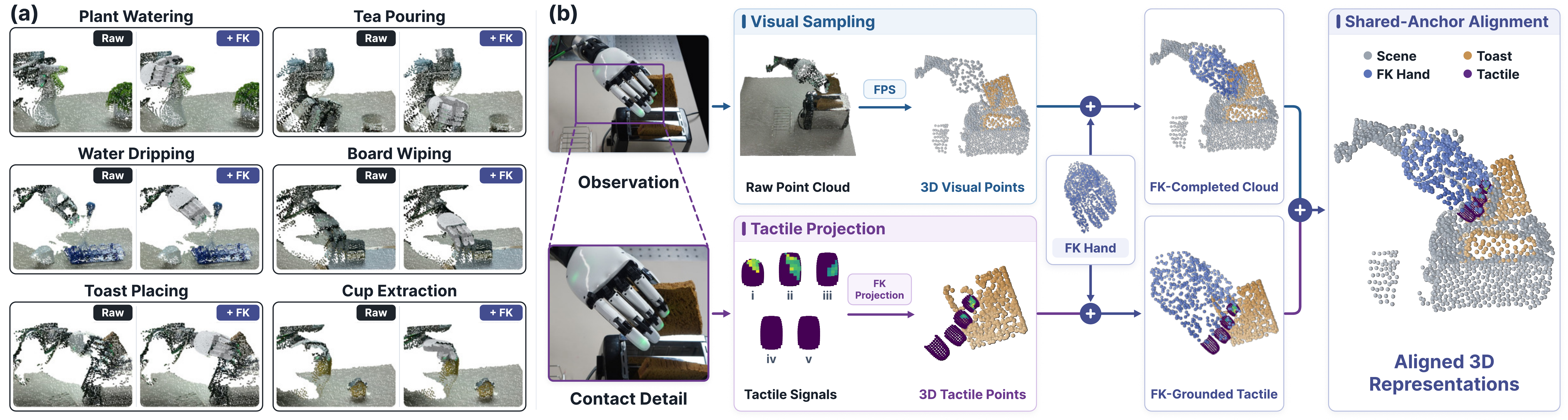}%
    \vspace{-1.0pt}
    \caption{\textbf{Hand-anchored 3D representations.} \textbf{(a)} Raw and FK-augmented scene clouds for all six tasks. \textbf{(b)} On Toast Placing, the same hand model places the five fingertip arrays and the hand surface in the robot-base frame for spatially aligned scene and tactile encoding.}
    \label{fig:fk_tactile_flow}
\end{figure*}

\indent\textbf{3D scene representation.}
We back-project the RGB-D observation using the calibrated camera intrinsics and extrinsics into the robot-base frame. After cropping to the workspace, we use FPS to retain $N_S=4{,}000$ points with positions $X_i^{\mathrm{cam}}$ and colors $C_i$. We append the shared anchors to the scene points,
\begin{equation}
    P_i^{S} =
    \begin{bmatrix}
        X_i^{\mathrm{cam}} & C_i \\
        H_i^{S} & E^{S}
    \end{bmatrix}
    \in \mathbb{R}^{(N_S+K)\times 6}.
    \label{eq:havita_scene}
\end{equation}
Each row of $E^{S}$ repeats a separate learned three-channel vector for the anchor samples. Anchor positions follow the hand model, while observations of the surrounding object come from the visible RGB-D points (Fig.~\ref{fig:fk_tactile_flow}).

\indent\textbf{Shared-anchor feature extraction.}
The taxels, camera points, and hand samples have different spatial densities. Sampling patch centers independently in the two branches could discard different hand locations. We therefore retain the $K$ anchors as shared query centers in both PointNeXt~\cite{qian2022pointnext} and Uni3D~\cite{zhou2024uni3d} (Fig.~\ref{fig:teaser}b).

In the tactile branch, PointNeXt aggregates features over spatial neighborhoods of the combined taxel and hand cloud. At the finest scale, we select 128 taxel centers by FPS and average the features of their 16 nearest taxels. We gather the shallow hand features directly at the selected surface indices. At coarser scales, we interpolate features back to both sets of centers using inverse-distance weights over the three nearest neighbors. We project the concatenated multiscale features and apply self-attention jointly to taxel and hand tokens. Thus, a hand anchor can incorporate measured forces through both spatial aggregation and attention to taxel tokens.

In the scene branch, Uni3D forms patches around 384 camera points selected by FPS and all $K$ hand anchors. Each 32-point neighborhood includes its center and draws its neighbors from the union of camera and hand points. Retaining the hand centers allows the encoder to associate each anchor with nearby visible object geometry and appearance.

In both branches, we add 3D position and binary point-source embeddings to tokens before the Transformer layers. The class tokens yield global scene and tactile features $S_i$ and $T_i$. We gather the updated hand tokens in the same anchor order to obtain $Z_i^S$ and $Z_i^T$. Corresponding rows describe the same hand location, even when the two sensors sample different parts of its neighborhood.

\subsection{Condition-Guided Tactile-Geometric Fusion}
\label{sec:havita_fusion}

\indent\textbf{Global action condition.}
The role of a contact depends on the instruction and the current hand configuration. We first encode this context using global tokens. A frozen CLIP text encoder~\cite{radford2021clip} and a learned projection produce the instruction token $L$. An MLP embeds the end-effector position, continuous roll, pitch, and yaw, and hand joint angles into a state token $s_i$. With two observations spaced 0.1\,s apart, the input comprises seven tokens of width $d=1024$,
\begin{equation}
    U_t = [L; s_{t-1}; s_t; T_{t-1}; S_{t-1}; T_t; S_t]
    \in \mathbb{R}^{7\times d}.
    \label{eq:havita_policy}
\end{equation}
The conditioning network $\mathcal{E}$ adds modality and temporal embeddings, applies an 18-layer Transformer, and averages the valid output tokens to obtain the base action condition $c_t$. We retain the individual hand-anchor tokens separately so that the policy can use $c_t$ to decide which local features to combine.

\indent\textbf{Hand-anchored memory.}
For each modality $m\in\{S,T\}$, a projection $\pi_m$ maps the descriptors to width $d_h=256$. We add a shared 3D position encoding $\psi$, a learned modality embedding $e_m$, and a sinusoidal encoding $p_i$ of the frame index within the pair,
\begin{equation}
    \begin{aligned}
        M_i^{m} &= \pi_m(Z_i^{m})+\psi(H_i^{S})+e_m+p_i,\\
        M_t &= [M_{t-1}^{S}; M_t^{S}; M_{t-1}^{T}; M_t^{T}]
        \in \mathbb{R}^{4K\times d_h}.
    \end{aligned}
    \label{eq:havita_query}
\end{equation}
Within each frame, the scene and tactile tokens at each anchor share the same position and frame encodings. Keeping them separate lets the query assign different weights to geometry and touch at that location. The two frames together provide $4K=512$ tokens.

\indent\textbf{Gated late injection.}
The base condition $c_t$ reaches the action expert through a direct path and guides local retrieval through a second path. We add a linear projection $\varphi(c_t)$ to a learned query $q_0$. The readout $\mathcal{R}$ uses this query to compute a correction,
\begin{equation}
    \begin{aligned}
        c_t &= \mathcal{E}(U_t),\\
        g_t &= \mathcal{R}\bigl(q_0+\varphi(c_t),M_t\bigr),\\
        \widetilde{c}_t &= c_t+\tanh(\alpha)\,g_t.
    \end{aligned}
    \label{eq:havita_residual}
\end{equation}
Two readout blocks update the query via four-head cross-attention over $M_t$ and a feed-forward network, followed by a linear projection and layer normalization that map the final query to a correction $g_t$ of width $d$. The learned scalar $\alpha$ is shared across observations and controls the residual strength. We initialize it to zero so that the action expert initially receives $c_t$ unchanged. Thus, global tactile tokens inform $c_t$ through Eq.~\eqref{eq:havita_policy}, while the local correction enters immediately before action generation.

\begin{table*}[!t]
\centering
\caption{Full-Task Success Rates Across Six Real-World Contact-Rich Manipulation Tasks}
\label{tab:main_results}
\setlength{\tabcolsep}{6pt}
\begin{tabular}{lccccccc}
\toprule
Method & Board Wiping & Tea Pouring & Toast Placing & Cup Extraction & Water Dripping & Plant Watering & Avg. \\
\midrule
DP3~\cite{ze2024dp3} & 83.3\% & 80.0\% & 66.7\% & 66.7\% & 30.0\% & 40.0\% & 61.1\% \\
3D-ViTac~\cite{pmlr-v270-huang25e} & 86.7\% & 73.3\% & 60.0\% & 76.7\% & 36.7\% & 53.3\% & 64.4\% \\
FP3~\cite{yang2026fp3} & 73.3\% & 56.7\% & 70.0\% & 73.3\% & 33.3\% & 66.7\% & 62.2\% \\
\midrule
\textbf{TacSpace (Ours)} & \textbf{93.3\%} & \textbf{86.7\%} & \textbf{80.0\%} & \textbf{86.7\%} & \textbf{43.3\%} & \textbf{76.7\%} & \textbf{77.8\%} \\
\bottomrule
\end{tabular}\par\vspace{-4.5pt}
\end{table*}

\subsection{3D Tactile Policy}
\label{sec:havita_policy}

\indent\textbf{Action representation.}
At each policy update, we predict a 16-step chunk of 18-dimensional actions. Each action comprises a 6D end-effector pose offset and 12 absolute hand-joint angle targets. We express this offset in the robot-base frame relative to the end-effector pose measured at time~$t$, and standardize all action dimensions using the mean and standard deviation of the training demonstrations.

\indent\textbf{Flow-matching objective.}
We train the action expert by flow matching~\cite{lipman2023flow}. We sample a flow time $\tau$ using a beta schedule~\cite{BlackK-RSS-25}, rescaling a $\mathrm{Beta}(1.5,1)$ draw to $[0.001,1]$. For a normalized demonstration chunk $A_t$ and standard Gaussian noise $\epsilon\sim\mathcal{N}(0,I)$, the interpolation and loss are
\begin{equation}
    \begin{aligned}
        A_t^\tau &= (1-\tau)A_t+\tau\epsilon,\\
        \mathcal{L}_{\mathrm{FM}} &=
        \mathbb{E}_{A_t,\epsilon,\tau}\!\left[
          \left\|v_\theta(A_t^\tau,\tau,\widetilde{c}_t)
          -(\epsilon-A_t)\right\|_{2}^{2}
        \right].
    \end{aligned}
    \label{eq:havita_flow}
\end{equation}
The velocity model $v_\theta$ projects the noisy action chunk into 16 step tokens, which an 18-layer causal Transformer processes under adaptive layer normalization (AdaLN) modulated by $\widetilde{c}_t$ and the flow-time embedding. Causal self-attention prevents each token from attending to future action steps. A linear head predicts the velocities.

\indent\textbf{Training and execution.}
We load the Uni3D scene backbone and the multimodal Transformer from pretrained 3D weights~\cite{zhou2024uni3d,yang2026fp3}. We train them jointly with the newly initialized tactile encoder, local readout, and action expert, keeping the text encoder frozen. At inference, the action expert transforms Gaussian noise into an action chunk by integrating the learned velocity field under the fixed condition $\widetilde{c}_t$. After executing a prefix of the chunk, we update the condition using the latest scene, tactile, and proprioceptive observations and replan.

\section{Experiments}
\label{sec:experiments}

\subsection{Experimental Setup}
\label{sec:experimental_setup}

\subsubsection*{Hardware and Observations}
\begin{figure}[!b]
\centering
\includegraphics[width=0.86\linewidth]{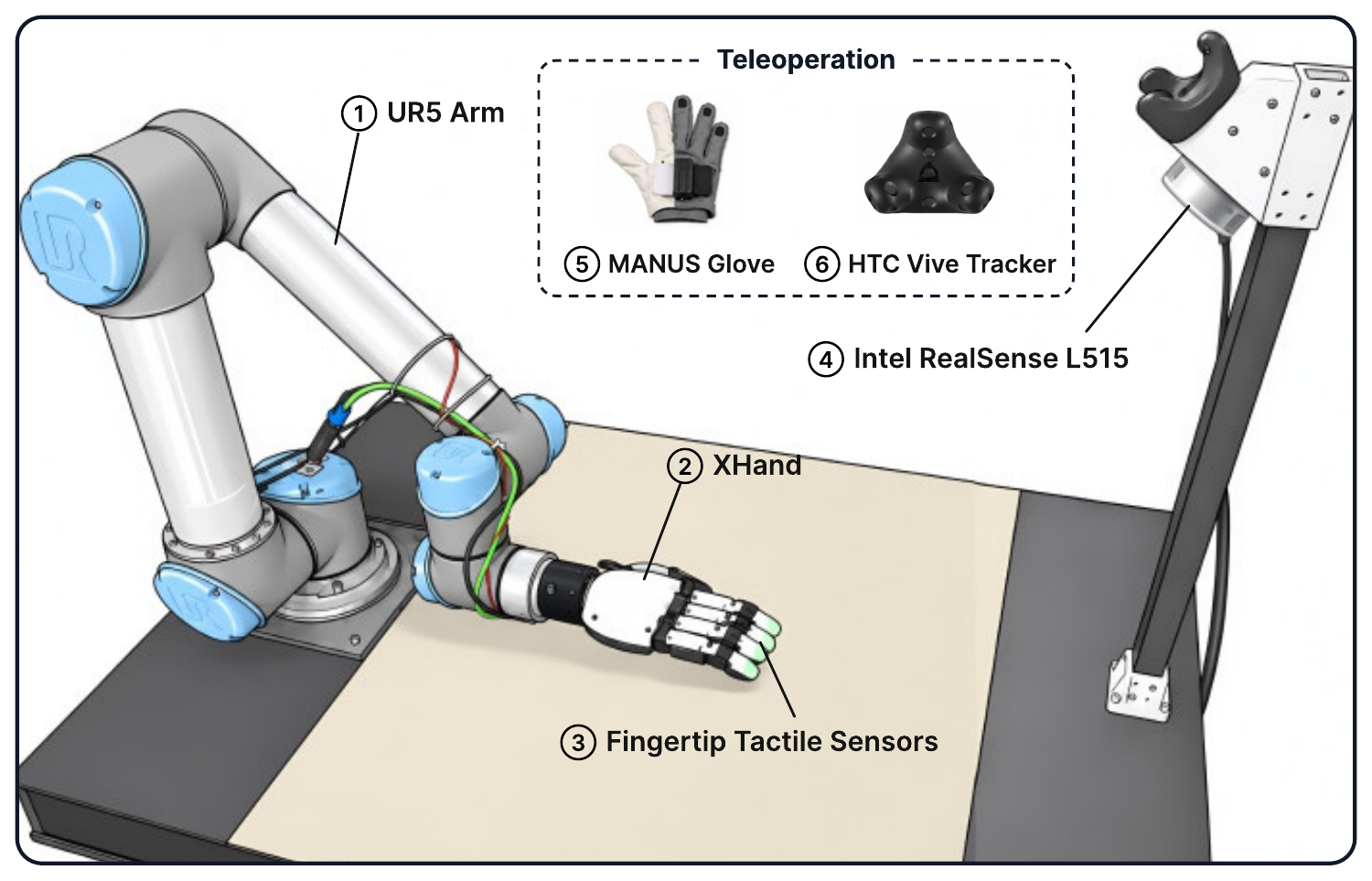}%
\vspace{-2.0pt}
\caption{\textbf{Real-world hardware and teleoperation setup.} The platform comprises a UR5 arm (1), a 12-DoF five-fingered XHand (2) with three-axis fingertip tactile sensors (3), and a fixed Intel RealSense L515 RGB-D camera (4), teleoperated via a MANUS glove (5) and an HTC Vive tracker (6).}
\label{fig:hardware_setup}
\end{figure}

We evaluate TacSpace on a UR5 arm equipped with a 12-DoF right XHand (Fig.~\ref{fig:hardware_setup}).
A fixed Intel RealSense L515 captures aligned RGB-D images at 30\,Hz, and three-axis tactile arrays on the five fingertips provide 120 taxels each.
At each step, the policy receives 4,000 colored scene points, 512 FK hand points, 600 3D taxel positions, and the 6-DoF end-effector pose in the robot-base frame, alongside 600 calibrated three-axis taxel forces in local fingertip frames, 12 hand joint angles, and a language instruction.
We record demonstrations at 10\,Hz by teleoperating the arm and hand with an HTC Vive tracker and a MANUS glove.

\subsubsection*{Tasks and Demonstrations}
\begin{figure*}[t]
\centering
\includegraphics[width=\textwidth]{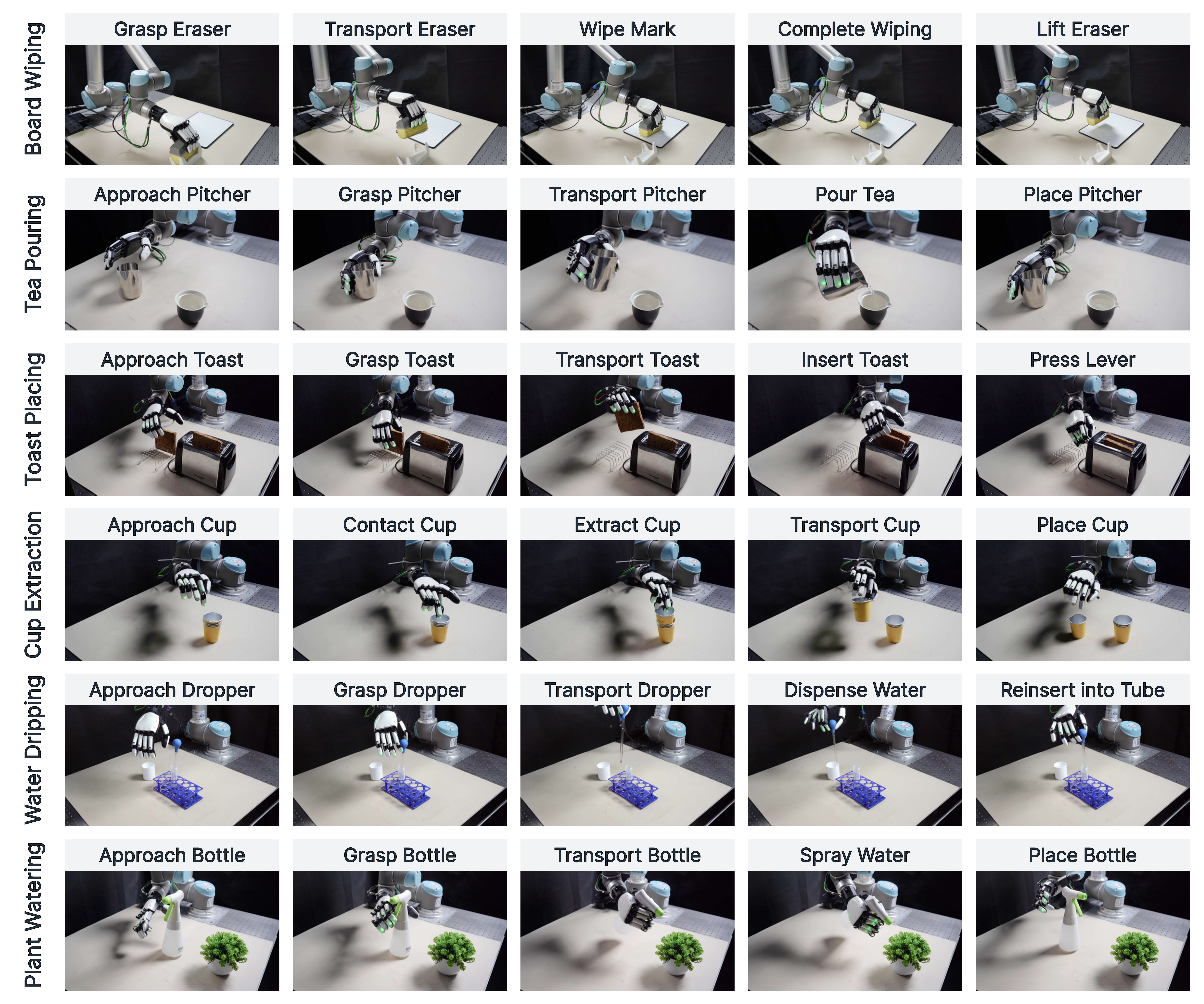}%
\vspace{-3.5pt}
\caption{\textbf{Closed-loop real-world rollouts of TacSpace.} Each row shows the five sequential execution stages of a contact-rich task on the UR5--XHand platform.}
\label{fig:rollouts}
\vspace{2.5pt}
\end{figure*}

We evaluate TacSpace on six real-world contact-rich manipulation tasks: Board Wiping, Tea Pouring, Toast Placing, Cup Extraction, Water Dripping, and Plant Watering (Fig.~\ref{fig:rollouts}). These tasks span tool use, sustained surface contact, compliant object separation, and constrained insertion. We collect 80 demonstrations per task under the nominal setup (480 in total) and pool them for multi-task supervised fine-tuning (SFT) of a single shared TacSpace base policy. For out-of-distribution evaluation, we test this base policy zero-shot on four tasks, and adapt it per task via LoRA fine-tuning on 30 out-of-distribution demonstrations each in Toast Placing and Plant Watering. The object and scene variations and evaluation protocol are described in Section~\ref{sec:generalization}.

\subsubsection*{Baselines and Training Protocol}
We compare TacSpace with DP3~\cite{ze2024dp3}, 3D-ViTac~\cite{pmlr-v270-huang25e}, and FP3~\cite{yang2026fp3}, following their official architectures and training configurations. Under their standard protocols, DP3 and 3D-ViTac are trained per task (80 demonstrations), whereas FP3 and TacSpace undergo multi-task SFT on all 480 demonstrations and are evaluated with a single shared checkpoint. In TacSpace, multi-task SFT uses AdamW for 30 epochs (batch size 128; learning rates $10^{-5}$ for pretrained and $10^{-4}$ for new modules); for 30-demonstration few-shot adaptation, we freeze low-level geometric layers and apply rank-16 LoRA to the upper encoder blocks, local readout $\mathcal{R}$ (with gate $\alpha$), and action expert $v_\theta$. We train all policies on eight NVIDIA A800 GPUs and deploy them on an RTX 4090 GPU with a common execution horizon of eight steps at 10\,Hz. For TacSpace, we integrate the learned velocity field from $\tau=1$ to $\tau=0$ in ten uniform Euler steps to generate a 16-step action chunk. The robot executes the first eight actions before replanning from the latest observation pair.

\subsubsection*{Evaluation Metrics}
We evaluate each policy for 30 real-world trials per task under the nominal setup, resetting the arm and hand to a shared task-specific home pose and placing objects within matched initial regions before each trial. A trial is successful if the robot completes all five stages in Fig.~\ref{fig:rollouts} without human intervention: wiping the marker strokes clean and lifting the eraser off the board in Board Wiping; pouring liquid into the receiving cup without spilling outside and returning the pitcher in Tea Pouring; inserting the rack-held bread slice into the slot and pressing the lever in Toast Placing; extracting the top cup uncrushed onto the table in Cup Extraction; dispensing water into the target container and reinserting the dropper into its tube in Water Dripping; and watering the plant before returning the bottle in Plant Watering. Dropping or tipping over an object, exceeding the time limit, or triggering a protective stop is recorded as a failure.

\subsection{Performance on Contact-Rich Manipulation Tasks}
\label{sec:main_results}

Table~\ref{tab:main_results} reports full-task success rates across the six contact-rich tasks. With a single multi-task policy, TacSpace achieves a 77.8\% mean success rate, exceeding the best-performing baseline by 13.4 percentage points and leading on all six tasks. Among the vision-only baselines, FP3 performs competitively in Plant Watering through pretrained 3D scene encoding, yet drops to 56.7\% in Tea Pouring under metallic reflections and two-frame pooling without temporal order during pouring pauses. In contrast, DP3 removes color channels and preserves two-frame order, remaining stable in Tea Pouring, but drops to 40.0\% without tactile sensing in Plant Watering. TacSpace overcomes both limitations by combining 3D scene features with explicit temporal conditioning and 3D tactile feedback, substantially improving both Tea Pouring and Plant Watering. By mapping fingertip tactile feedback into the point cloud, 3D-ViTac improves on sustained-contact tasks such as Board Wiping and Cup Extraction. Still, pooling visual points and isolated fingertip taxels into a single global feature without full hand morphology or finger-level spatial alignment limits its accuracy in Toast Placing, Water Dripping, and Plant Watering. TacSpace completes occluded finger geometry with the FK hand cloud and couples fingertip forces to local scene geometry via gated anchor querying, improving both constrained alignment and fine contact control.

Fig.~\ref{fig:rollouts} shows closed-loop rollouts of TacSpace across the five stages of each task. Qualitatively, TacSpace addresses two recurring challenges for the baselines: hand occlusion during alignment and multi-finger coordination during contact. When approaching narrow openings in Toast Placing and Water Dripping, the hand often blocks the camera's view of the target. Baselines without full hand geometry frequently collide with the slot or tube edges. The FK hand cloud supplies the occluded finger geometry in the robot-base frame, allowing TacSpace to align the bread slice and dropper tip accurately. Once in contact, local anchor querying couples fingertip forces with nearby object geometry. TacSpace maintains steady downward pressure in Board Wiping and separates nested cups without slipping or crushing the outer cup in Cup Extraction. It also holds tools steady while individual fingers squeeze the bulb in Water Dripping or pull the trigger in Plant Watering.

\subsubsection*{Failure Case Analysis}

\begin{figure}[t]
\centering
\includegraphics[width=\linewidth]{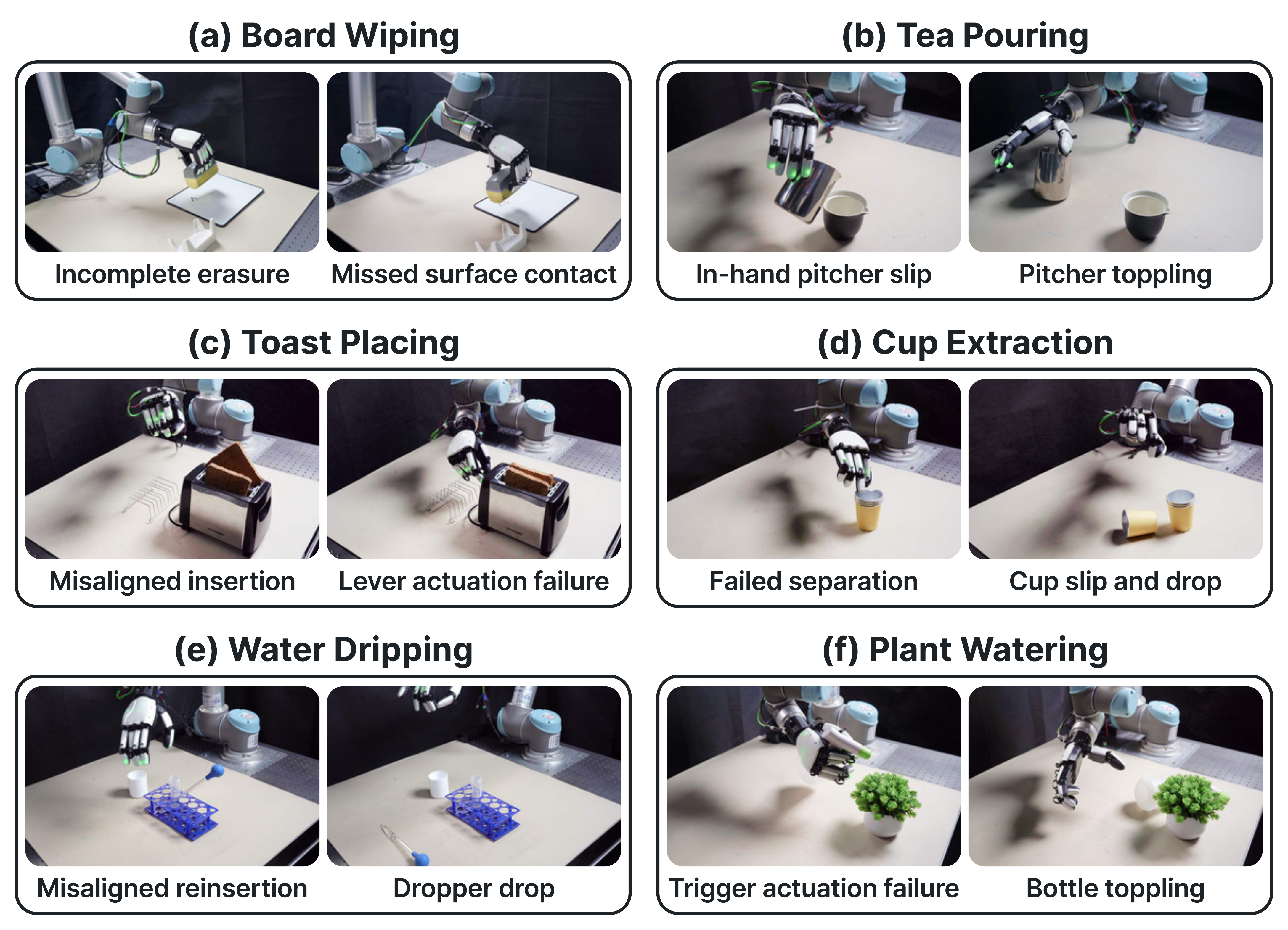}%
\vspace{-1.2pt}
\caption{\textbf{Representative failure cases.} Examples illustrate typical geometric misalignment, grasp slip, and actuation errors across the six tasks (a--f).}
\label{fig:failure_cases}
\end{figure}

Fig.~\ref{fig:failure_cases} summarizes representative failure modes across the six tasks. Without explicit 3D hand morphology, self-occlusion obscures finger--object clearance during approach, leading to missed surface contact, collisions at narrow slots or tube openings, and unintended container tipping (Fig.~\ref{fig:failure_cases}a--c,~e,~f). Embedding the FK hand cloud in the robot-base frame allows TacSpace to largely avoid these geometric errors. Once in contact, lacking localized three-axis force feedback hinders multi-finger pressure regulation, resulting in incomplete wiping, grasp slip or failed separation on curved and compliant objects, and partial lever or trigger travel under rising resistance (Fig.~\ref{fig:failure_cases}a--f). By coupling fingertip forces with local geometry via hand-anchored querying, TacSpace substantially reduces these contact failures, with remaining errors mainly arising from pre-contact depth noise or unsensed palm contact.

\subsection{Generalization and Robustness}
\label{sec:generalization}

\begin{figure}[!b]
\centering
\includegraphics[width=\linewidth]{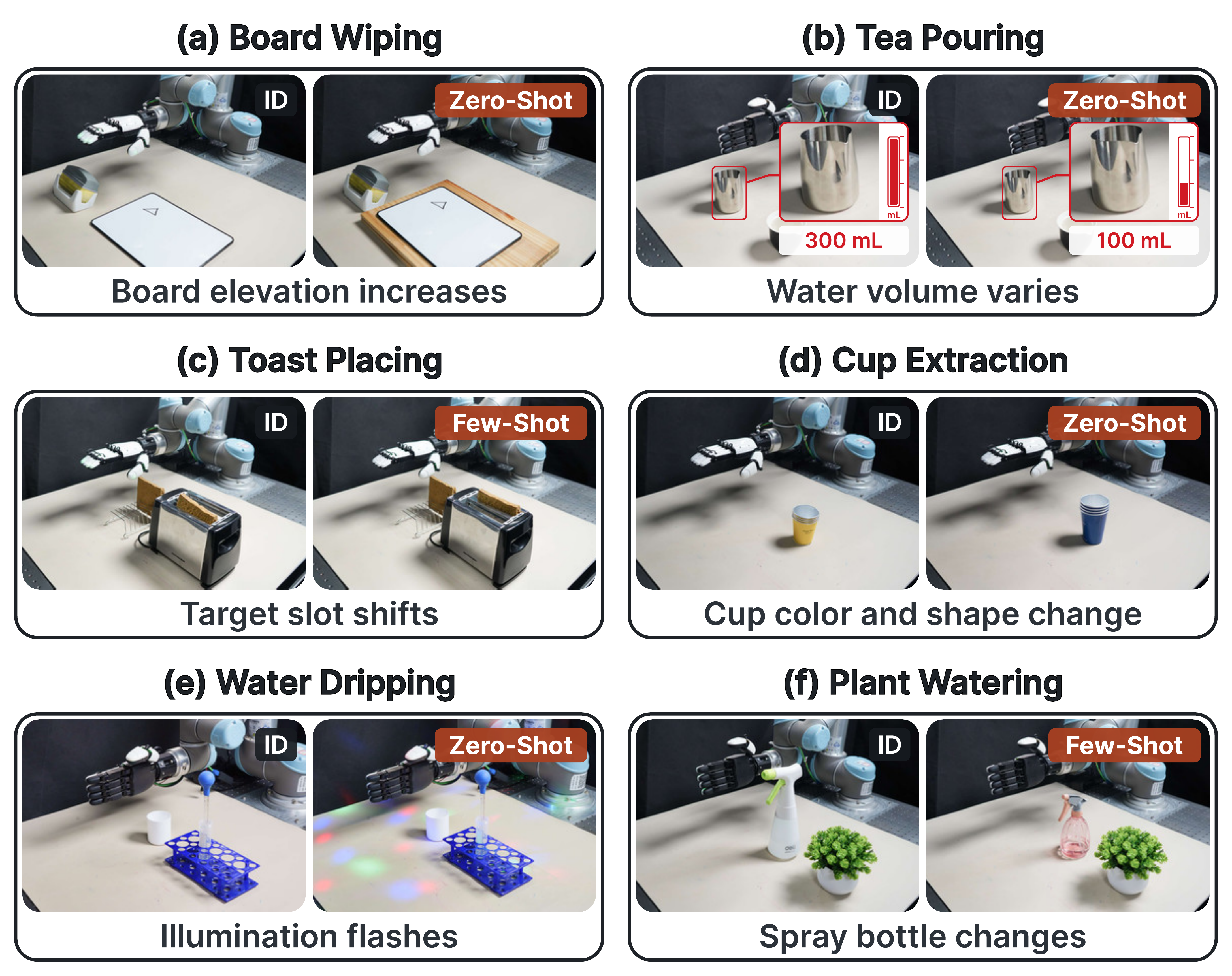}%
\vspace{-1.2pt}
\caption{\textbf{In-distribution (ID) and out-of-distribution (OOD) evaluation setups.} Each pair compares the nominal ID setup with its zero-shot or few-shot variation across the six manipulation tasks.}
\label{fig:adaptation_conditions}
\end{figure}

We further evaluate the out-of-distribution generalization of the multi-task policies FP3 and TacSpace across six task-specific variations (Fig.~\ref{fig:adaptation_conditions}), testing each shared base policy zero-shot on four tasks and adapting it via 30-demonstration LoRA fine-tuning on the remaining two, with 15 real-world trials per condition under the nominal criteria. The four zero-shot variations test robustness to changes in workspace height, object load, appearance and shape, and lighting: raising the board elevation in Board Wiping, reducing the initial water volume from 300\,mL to 100\,mL in Tea Pouring, changing the cup color and shape in Cup Extraction, and introducing flashing illumination in Water Dripping. The two few-shot variations alter target placement or tool geometry, requiring adjustments to the approach trajectory and grasp posture: shifting the target toaster slot in Toast Placing and replacing the spray bottle in Plant Watering.

\begin{table}[!t]
\centering
\caption{Out-of-Distribution Generalization of Multi-Task Policies Across Zero-Shot and Few-Shot Settings}
\label{tab:adaptation}
\setlength{\tabcolsep}{6.5pt}
\begin{tabular}{llcc}
\toprule
Task & Setting & FP3~\cite{yang2026fp3} & \textbf{TacSpace (Ours)} \\
\midrule
Board Wiping & Zero-Shot & 46.7\% & \textbf{86.7\%} \\
Tea Pouring & Zero-Shot & 40.0\% & \textbf{66.7\%} \\
Toast Placing & Few-Shot & 20.0\% & \textbf{46.7\%} \\
Cup Extraction & Zero-Shot & 60.0\% & \textbf{73.3\%} \\
Water Dripping & Zero-Shot & 20.0\% & \textbf{33.3\%} \\
Plant Watering & Few-Shot & 0.0\% & 
\textbf{26.7\%} \\
\bottomrule
\end{tabular}
\end{table}

\begin{table*}[!t]
\centering
\caption{Ablation Study Across Six Real-World Contact-Rich Manipulation Tasks (Success Rate)}
\label{tab:ablation}
\setlength{\tabcolsep}{6pt}
\begin{tabular}{lccccccc}
\toprule
Variant & Board Wiping & Tea Pouring & Toast Placing & Cup Extraction & Water Dripping & Plant Watering & Avg. \\
\midrule
w/o Hand Query & 76.7\% & 63.3\% & 60.0\% & 66.7\% & 26.7\% & 60.0\% & 58.9\% \\
w/ Hand Query & 86.7\% & 76.7\% & 70.0\% & 80.0\% & 40.0\% & 66.7\% & 70.0\% \\
\textbf{TacSpace (Ours)} & \textbf{93.3\%} & \textbf{86.7\%} & \textbf{80.0\%} & \textbf{86.7\%} & \textbf{43.3\%} & \textbf{76.7\%} & \textbf{77.8\%} \\
\bottomrule
\end{tabular}
\end{table*}

Table~\ref{tab:adaptation} summarizes the out-of-distribution results. Across the four zero-shot tasks, TacSpace achieves a 65.0\% mean success rate, exceeding FP3 (41.7\%) by 23.3 percentage points, while also attaining higher success rates under few-shot adaptation in Toast Placing (46.7\% vs.\ 20.0\%) and Plant Watering (26.7\% vs.\ 0.0\%). In the zero-shot evaluations, TacSpace maintains high stability under board-height elevation in Board Wiping (86.7\% vs.\ 46.7\%), and achieves higher success rates under water-volume variation in Tea Pouring (66.7\% vs.\ 40.0\%), altered cup color and shape in Cup Extraction (73.3\% vs.\ 60.0\%), and flashing illumination in Water Dripping (33.3\% vs.\ 20.0\%). This stems from co-anchoring local scene geometry and three-axis fingertip forces on the FK hand cloud, which provides a stable hand-geometry reference across appearance, shape, and illumination changes while enabling direct force-guided regulation of pressing and grasping states. Likewise, under few-shot fine-tuning with only 30 demonstrations, updating the upper encoder blocks, local readout, and action expert over shared hand anchors adapts to shifted-slot alignment and multi-finger trigger actuation on the new spray bottle more effectively than vision-only fine-tuning.

\subsection{Ablation Studies}
\label{sec:ablations}

We compare three model variants across all six tasks to examine the respective roles of FK hand-cloud querying (Sec.~\ref{sec:havita_rep}) and condition-guided local retrieval (Sec.~\ref{sec:havita_fusion}). \textbf{w/o~Hand Query} retains base-frame fingertip taxels but removes both the FK hand-surface cloud and the local readout, conditioning action generation only on separately encoded and globally pooled scene and 3D tactile features together with robot state and language. \textbf{w/~Hand Query} embeds the FK hand cloud $(H_i^S, E^S)$ and $(H_i, E^T)$ to query local hand--object geometry and fingertip forces within the scene and tactile encoders while disabling the local readout, fusing multimodal information solely through global observation tokens in the base conditioning network. \textbf{TacSpace} retains the FK hand cloud and performs condition-guided local retrieval over shared hand anchors with late residual injection. All three variants are trained on the same demonstrations with an identical backbone and training budget, and are evaluated under the same protocol. As shown in Table~\ref{tab:ablation}, w/o~Hand Query achieves an average success rate of 58.9\%, adding the FK hand cloud raises w/~Hand Query to 70.0\%, and incorporating local retrieval with residual injection brings TacSpace to 77.8\%.

\begin{figure*}[!t]
\centering
\includegraphics[width=\textwidth]{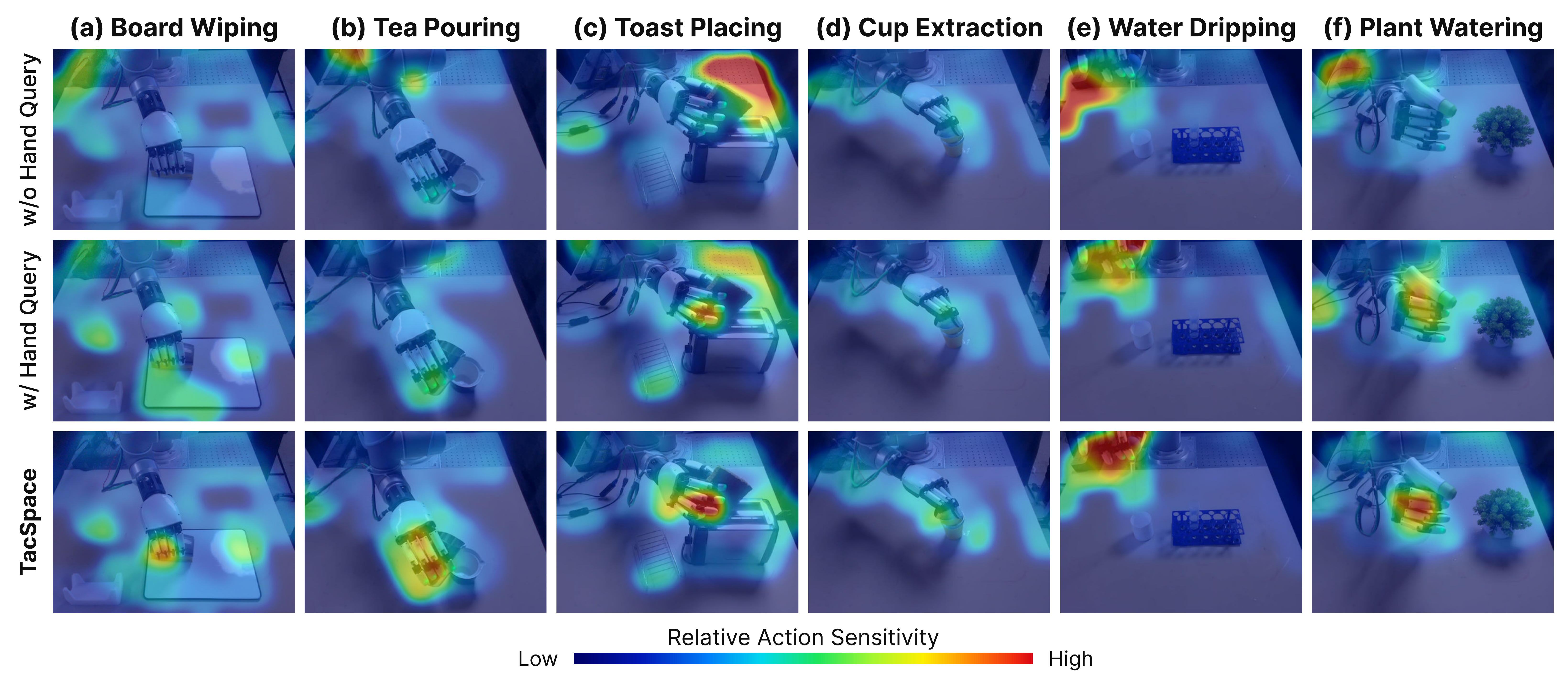}%
\vspace{-2.0pt}
\caption{\textbf{Spatial action sensitivity across six tasks.} Heatmaps show relative action changes under local scene point-cloud masking. Unlike the ablations, TacSpace concentrates sensitivity on the manipulating hand and active contact regions.}
\label{fig:action_sensitivity}
\end{figure*}

Without explicit hand geometry, w/o~Hand Query relies on partial single-view camera observations of the hand while feeding global 3D tactile tokens pooled only from the fingertips directly into the conditioning network. During approach and under occlusion, lacking 3D hand posture, this global tactile input perturbs the base visual condition, causing slot- and grasp-alignment errors in Toast Placing and Cup Extraction while leaving overall performance (58.9\%) below the vision-only counterpart FP3 (62.2\%, Table~\ref{tab:main_results}) trained on the same backbone and multi-task protocol. By placing the FK hand cloud in the same base frame, w/~Hand Query completes occluded hand morphology and queries nearby scene geometry and fingertip forces around shared hand anchors; this links finger posture and touch to surrounding object surfaces, markedly improves tasks that rely on hand--object geometric alignment, and raises the overall success rate (70.0\%) above all baselines. Even so, w/~Hand Query still compresses each frame's scene and tactile representations into global tokens, diluting finger-level contact cues during pooling. In tasks requiring multi-finger coordination and sustained force regulation, this variant suffers from pitcher pose drift or grasp slip as the center of mass shifts during Tea Pouring, excessive pinch force that deforms the outer cup in Cup Extraction, and difficulty balancing a secure hold with controlled trigger or bulb actuation in Plant Watering and Water Dripping. By retrieving scene and tactile features at shared hand anchors and applying a gated residual to the action condition, TacSpace couples fingertip contact feedback to adjacent object geometry without disrupting the base conditioning representation. Section~\ref{sec:analysis} further analyzes these three variants through spatial action sensitivity, 3D hand-target accuracy, and counterfactual modality perturbations.

\subsection{Visualizations and Analysis}
\label{sec:analysis}

\begin{figure}[!b]
\centering
\includegraphics[width=\linewidth]{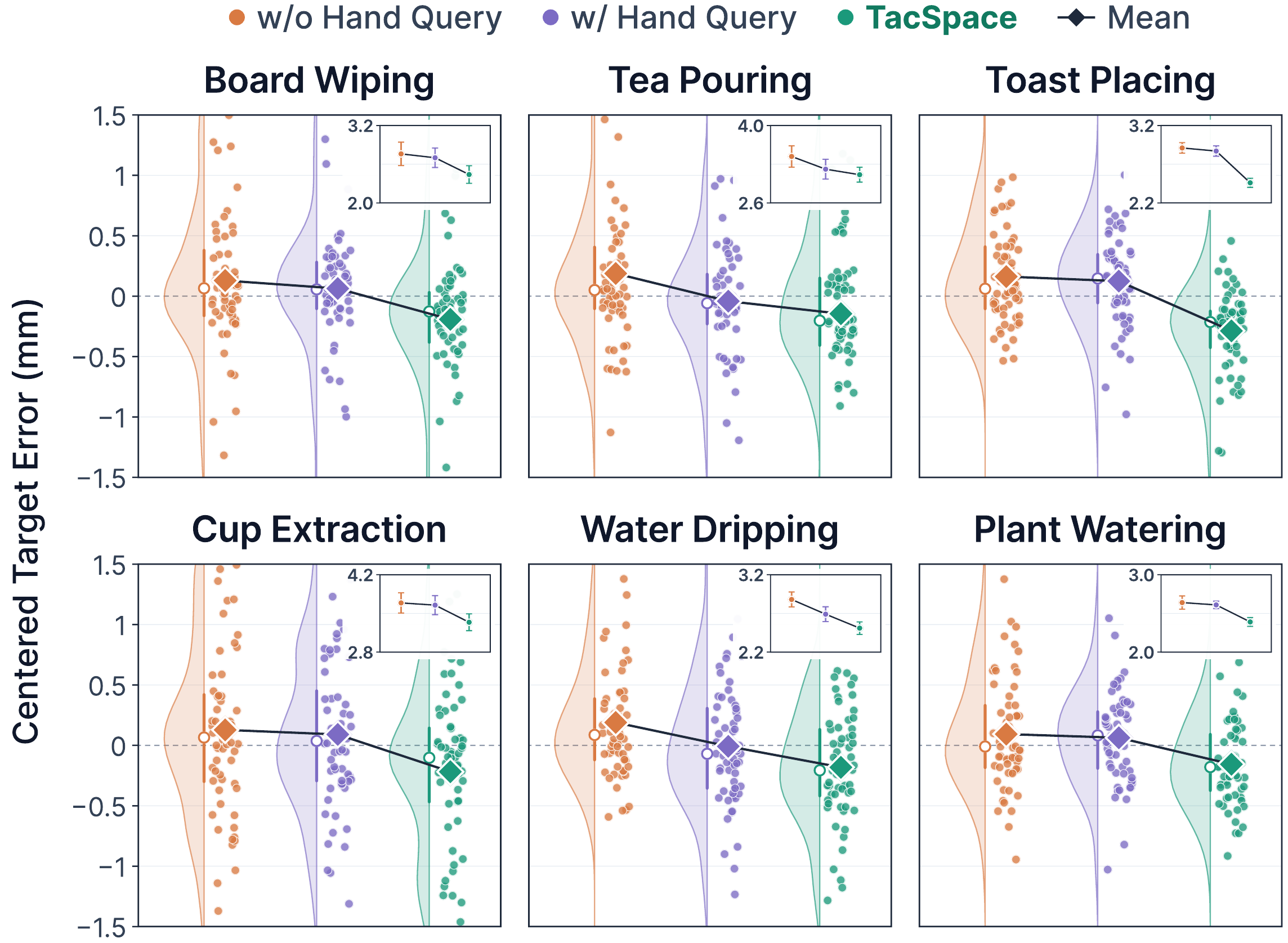}%
\vspace{-2.5pt}
\caption{\textbf{3D hand-target prediction errors.} Observation-centered 8-step finger-pad errors (mm) across 60 unseen observations per task, with top-right insets showing the corresponding uncentered raw errors (mean $\pm$ SE, mm).}
\label{fig:exact20k_raincloud}
\end{figure}

\begin{figure*}[!t]
\centering
\includegraphics[width=\textwidth]{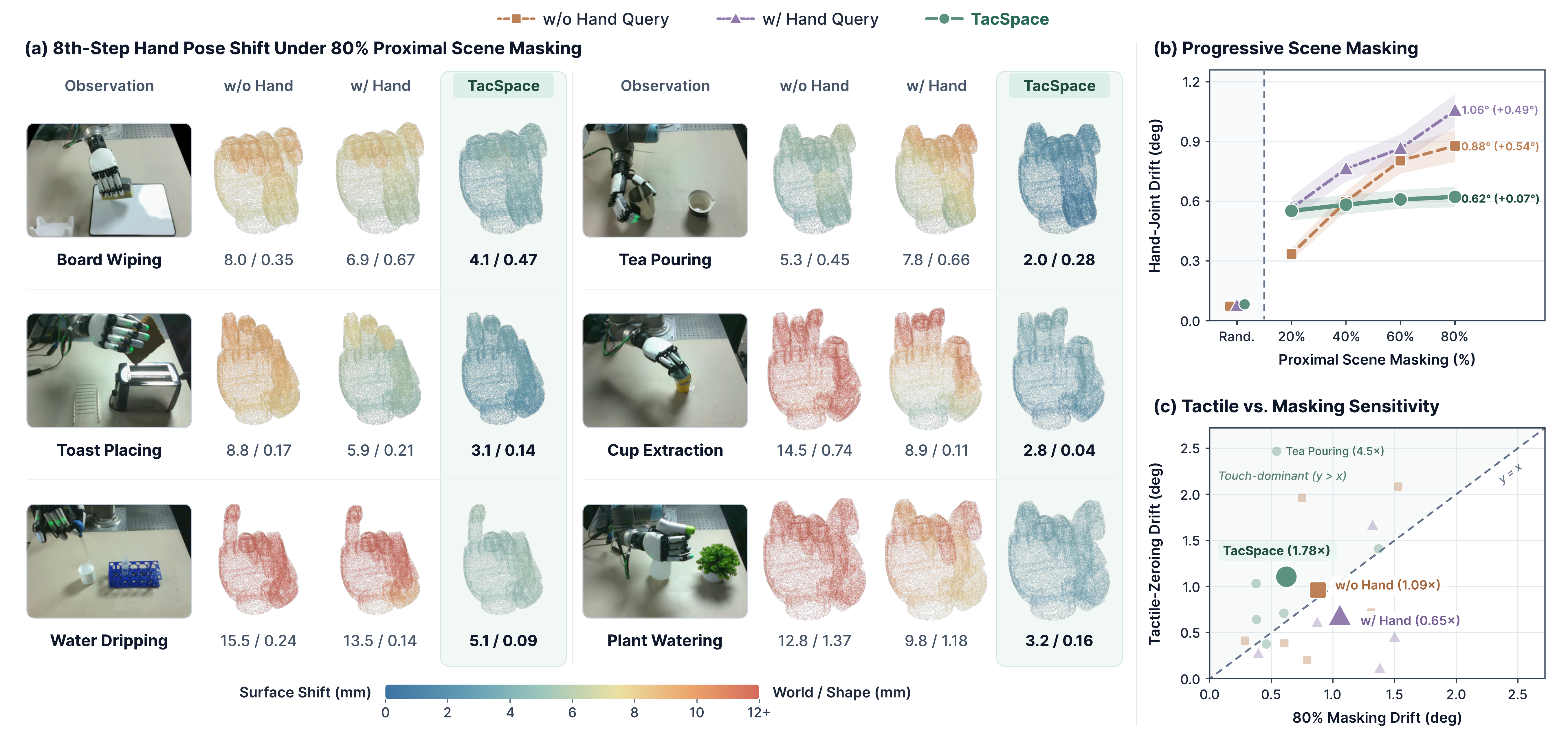}%
\vspace{-2.0pt}
\caption{\textbf{Counterfactual masking and tactile sensitivity.} \textbf{(a)} Reconstructed 8th-step 3D hand clouds at $80\%$ proximal scene masking vs.\ unperturbed poses (gray), colored by surface shift (bottom: World / Shape shifts, mm). \textbf{(b)} Mean 8-step hand-joint drift across progressive masking. \textbf{(c)} Tactile-zeroing vs.\ $80\%$ masking drift across per-task (faded) and pooled (solid) means, where TacSpace pairs minimal masking drift with strong overall tactile sensitivity ($y>x$).}
\label{fig:counterfactual_analysis}
\end{figure*}

We compare the three variants in terms of spatial action sensitivity (Fig.~\ref{fig:action_sensitivity}), 3D hand-target accuracy (Fig.~\ref{fig:exact20k_raincloud}), and counterfactual sensitivity to proximal scene masking and tactile zeroing (Fig.~\ref{fig:counterfactual_analysis}). We then examine how the hand-anchored query in TacSpace distributes attention between scene and tactile features across manipulation phases (Fig.~\ref{fig:readout_dynamics}).

\subsubsection*{Spatial Action Sensitivity}
To identify which 3D scene regions drive action generation, we measure relative action sensitivity by masking local neighborhoods of the current-frame scene point cloud. Holding the history frame, tactile readings, robot state, language instruction, and model-specific hand inputs fixed, we sample 64 probe centers from the 4,000 current-frame scene points via farthest-point sampling, with each center defining a local neighborhood of its 64 nearest points. We mask one neighborhood at a time and compute the root-mean-square change in predicted actions over the first 8 steps and 18 normalized action channels, averaged across two fixed initial flow-noise draws. Normalizing these changes across visible probe neighborhoods yields each region's relative contribution to action generation, which we project onto the camera image under a shared color scale (Fig.~\ref{fig:action_sensitivity}).

As shown in Fig.~\ref{fig:action_sensitivity}, w/o~Hand Query frequently scatters high sensitivity across background surfaces, tabletop edges, or the wrist and forearm---for example, highlighting background regions in Toast Placing and showing weak, dispersed responses near the contact area in Board Wiping and Tea Pouring. Adding the FK hand point cloud in w/~Hand Query shifts sensitivity toward the hand neighborhood, but the spatial response remains relatively broad across the surrounding workspace. In contrast, TacSpace concentrates pronounced hotspots directly on the manipulating hand and adjacent task-relevant regions: the hand--board contact area in Board Wiping, the fingers grasping the pitcher in Tea Pouring, the hand hovering over the toaster slot in Toast Placing, the grasping hand in Cup Extraction, and the hand--tool interaction regions in Water Dripping and Plant Watering. These comparisons show that anchoring visual and tactile features to the FK hand cloud and reading them out through the global query focuses action generation on the 3D geometry of the manipulating hand and active contact region.

\subsubsection*{3D Hand-Target Accuracy}
To evaluate action precision in 3D task space, we decode each predicted 8-step action chunk into the robot-base frame via hand forward kinematics and compute the mean Euclidean distance between predicted and demonstration finger-pad centers across 60 unseen observations per task. We sample these observations from close-range alignment and contact stages, as different reaching paths in free space can succeed equally well, whereas near-contact manipulation requires millimeter-accurate finger placement. Because motion amplitude varies across manipulation phases, we subtract the three-variant mean error at each observation to remove phase-dependent baseline offsets while preserving exact millimeter differences among methods; Fig.~\ref{fig:exact20k_raincloud} plots these centered distributions over $[-1.5, 1.5]$\,mm alongside the full-sample uncentered raw millimeter errors in the top-right insets. Across all six tasks, both centered and raw mean errors decrease monotonically from w/o~Hand Query to w/~Hand Query and reach their minimum with TacSpace, which reduces raw mean error by $9.4\%$--$15.4\%$ relative to w/o~Hand Query. This separation is most pronounced in Toast Placing and Water Dripping, where TacSpace shifts the error distribution markedly downward.

\subsubsection*{Counterfactual Masking and Tactile Sensitivity}
Fig.~\ref{fig:counterfactual_analysis} evaluates control stability under close-range occlusion and sensory reliance during contact across 240 unseen contact observations, comprising 40 frames per task. Holding history frames, FK hand clouds, robot state, language, and initial flow noise fixed, we apply two independent perturbations relative to each variant's unperturbed prediction: proximal scene masking, which removes the $20\%$--$80\%$ of current-frame scene points nearest to the FK hand surface, and tactile zeroing, which zeroes two-frame fingertip taxel forces while keeping 3D point clouds intact. At $80\%$ proximal masking in Fig.~\ref{fig:counterfactual_analysis}a, the reconstructed 8th-step 3D hand clouds of both ablations deviate markedly from their unperturbed poses, incurring $5.3$--$15.5$\,mm of mean surface shift in the robot-base frame, whereas TacSpace achieves the lowest world shift on all six tasks at $2.0$--$5.1$\,mm while keeping wrist-aligned shape shift below $0.5$\,mm.

Across the 8-step horizon in Fig.~\ref{fig:counterfactual_analysis}b, uniform $40\%$ random dropout induces under $0.1^\circ$ of mean drift across all 12 hand joints for all variants, confirming that uniform point thinning has minimal effect compared with contiguous local occlusion. Under progressive proximal masking, w/o~Hand Query, which lacks the FK hand cloud and exhibits dispersed background sensitivity in Fig.~\ref{fig:action_sensitivity}, starts lower at $20\%$ where broader scene context remains visible, but climbs steeply to $0.88^\circ$ at $80\%$ as visible hand surfaces and surrounding object geometry are removed. Conversely, w/~Hand Query and TacSpace retain global scene context while sharing the FK hand cloud from Section~\ref{sec:havita_rep} to gather local hand--object neighborhoods around its $K$ anchors; removing the nearest $20\%$ contact points empties those immediate visual neighborhoods and induces nearly identical initial drifts. As masking expands from $20\%$ to $80\%$, however, w/~Hand Query continues rising steeply to $1.06^\circ$, whereas TacSpace adds only $0.07^\circ$ to plateau at $0.62^\circ$, remaining below w/~Hand Query across all levels and lowest among all variants from $40\%$ to $80\%$.

To distinguish tactile-driven stability from passive reliance on robot state or history, Fig.~\ref{fig:counterfactual_analysis}c compares tactile-zeroing drift against this $80\%$ visual masking drift. Without hand anchors, w/o~Hand Query shows comparable sensitivity to both perturbations at $1.09\times$ its visual masking drift, whereas global pooling in w/~Hand Query dampens tactile response to only $0.65\times$ its masking drift. Only TacSpace pairs the lowest visual masking drift with the strongest tactile response, reaching $1.78\times$ its masking drift overall and up to $4.5\times$ in Tea Pouring. Shared-anchor residual readout thus preserves strong sensitivity to fingertip forces while stabilizing contact-phase action predictions when current-frame near-hand geometry is lost.

\begin{figure*}[!t]
\centering
\includegraphics[width=\textwidth]{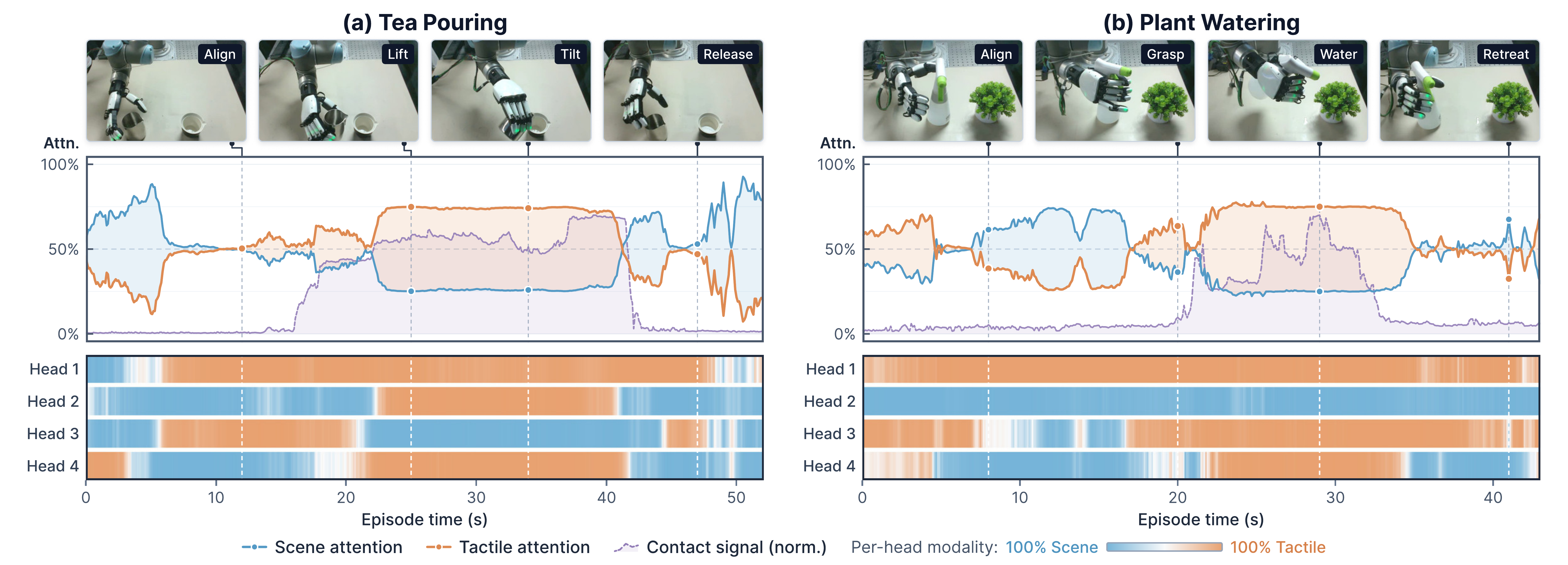}%
\vspace{-1.2pt}
\caption{\textbf{Hand-anchored visual-tactile querying in (a) Tea Pouring and (b) Plant Watering.} Blue and orange curves show the fractions of cross-attention assigned to scene and tactile anchors in the second readout block, averaged over the four heads, while the dashed purple curve shows fingertip normal force normalized by its single-trajectory peak. Each heatmap row shows one head's modality preference between vision and touch over time.}
\label{fig:readout_dynamics}
\end{figure*}

\subsubsection*{Hand-Anchored Querying Dynamics}
Fig.~\ref{fig:readout_dynamics} tracks how the hand-anchored query coordinates 3D scene geometry and fingertip touch over time along representative rollouts of Tea Pouring and Plant Watering. At each step, summing each head's cross-attention weights over the scene- and tactile-branch anchors in the two-frame hand memory $M_t$ yields the per-head modality preferences and their four-head average. Across both tasks, modality allocation shifts in close alignment with the physical stages of interaction. In Fig.~\ref{fig:readout_dynamics}a, scene features lead the initial approach in Tea Pouring and balance with touch during handle alignment; once the fingers close to lift the pitcher, tactile attention rises further alongside the contact signal and holds a steady plateau near $75\%$ throughout tilting and pouring under the shifting liquid load, before receding as the pitcher is set down and released. Plant Watering in Fig.~\ref{fig:readout_dynamics}b follows a similar transition, where scene features dominate bottle alignment, tactile attention climbs rapidly as the fingers grasp the spray bottle and sustains a comparable high plateau throughout aiming and watering under trigger force, and attention then relaxes toward an even split near $50\%$ between touch and scene geometry as the hand retreats.

The per-head heatmaps further show how individual attention heads specialize to produce this phase-dependent balance. Rather than learning redundant weights across heads, the query organizes its four heads into persistent modality anchors and phase-responsive heads. Across the sustained contact stages of lifting and tilting in Tea Pouring and grasping and watering in Plant Watering, three of the four heads lock onto tactile features while the fourth continues to track scene geometry, accounting for the $75\%$ tactile plateau in the mean curves. Specifically, in Plant Watering, Head~1 and Head~2 remain dedicated to tactile and scene anchors, respectively, across the entire trajectory, whereas Heads~3 and~4 dynamically switch from alignment-stage scene focus to tactile anchors as the grasp forms and the trigger is actuated. In Tea Pouring, Head~1 locks onto tactile anchors after the initial approach, whereas during lifting and pouring Heads~2 and~4 switch from scene to tactile anchors while Head~3 reciprocally shifts to preserve scene context. This division of labor enables the hand-anchored query to amplify finger-level force feedback during contact-intensive manipulation while continuously retaining 3D spatial awareness of the surrounding scene.

\section{Conclusion}
\label{sec:conclusion}

We presented \textbf{TacSpace}, a language-conditioned 3D visual-tactile policy framework that anchors visual and tactile observations to the articulated hand for contact-rich dexterous manipulation. By placing forward-kinematics hand geometry and fingertip taxel measurements in a shared robot-base frame, TacSpace completes occluded hand morphology and resolves the spatial mismatch between single-view scene point clouds and 3D tactile signals. Guided by the base policy condition, TacSpace retrieves corresponding local scene and tactile features at shared hand anchors and refines the action condition via a gated residual, relating fingertip contact feedback to nearby object geometry while preserving the global multimodal representation. Real-world experiments across six contact-rich manipulation tasks show that TacSpace substantially outperforms vision-only and global visual-tactile baselines, while achieving consistent gains over its vision-only counterpart across zero-shot and few-shot out-of-distribution scene, object, and lighting variations. Further ablations and counterfactual analyses confirm that our hand-anchored representation focuses action generation on active contact regions, reduces 3D hand-target errors, stabilizes contact-phase action predictions under severe proximal occlusion while preserving strong fingertip force sensitivity, and dynamically balances visual and tactile cues across manipulation stages. Future work will extend TacSpace beyond fingertip tactile arrays and single-view RGB-D observations to full-hand tactile sensing and multi-view perception, while exploring large-scale pretraining of the 3D tactile encoder on human visual-tactile manipulation data.

\bibliographystyle{IEEEtran}
\bibliography{main}

\end{document}

%% file: preamble.tex
\usepackage{amsmath,amssymb,amsfonts}
\usepackage{graphicx}
\usepackage{booktabs}
\usepackage{array}
\usepackage[dvipsnames]{xcolor}
\usepackage[hyphens]{url}
\makeatletter
\providecommand{\@LN}[2]{}
\providecommand{\backcite}[2]{}
\def\@IEEEfigurecaptionsepspace{\vskip 1.0pt\relax}
\makeatother

\usepackage{xspace}
\makeatletter
\DeclareRobustCommand\onedot{\futurelet\@let@token\@onedot}
\def\@onedot{\ifx\@let@token.\else.\null\fi\xspace}

\makeatother

\usepackage[normalem]{ulem}